\ifdefined\pdfminorversion\pdfminorversion=7\fi
\documentclass[11pt]{article}
\usepackage{natbib}
\usepackage{kernelrank}
\usepackage{multirow}
\usepackage{xurl}
\setcitestyle{authoryear,round,citesep={;},aysep={,},yysep={;}}
\hypersetup{pdftitle={KernelRank: Benchmarking LLM Kernel Optimization for RSI Infrastructure across GPU, PPU, and NPU},pdfauthor={Yuheng Si, Jiacheng Lu, Lingyi Du, Linye Lyu, Haoji Liu, Yuyue Huang, Weicheng Fang, Liangyu Wang, Kun Zhan, Nanfei Ye, Yu Liu, Cheng Zhuo, Xunzhao Yin, Yu Li}}

\begin{document}
\begin{kernelrankfrontmatter}
\kernelranktitle{
KernelRank: Benchmarking LLM Kernel Optimization for RSI Infrastructure across GPU, PPU, and NPU
}{%
  \textcolor{KRInk}{Yuheng Si\textsuperscript{1,*}, Jiacheng Lu\textsuperscript{1,*},
  Lingyi Du\textsuperscript{2}, Linye Lyu\textsuperscript{2},
  Haoji Liu\textsuperscript{3}, Yuyue Huang\textsuperscript{1}, Weicheng Fang\textsuperscript{1}}\\
  \textcolor{KRInk}{Liangyu Wang\textsuperscript{4},
  Kun Zhan\textsuperscript{2}, Nanfei Ye\textsuperscript{2,\ensuremath{\ddagger}},
  Yu Liu\textsuperscript{2,\ensuremath{\ddagger}}, Cheng Zhuo\textsuperscript{1},
  Xunzhao Yin\textsuperscript{1}, Yu Li\textsuperscript{1,\ensuremath{\dagger}}}\\[3pt]
  \textsuperscript{1}Zhejiang University\quad
  \textsuperscript{2}Li Auto Inc.\quad
  \textsuperscript{3}Nankai University\quad
  \textsuperscript{4}KAUST\quad
  \textsuperscript{5}HiRun\\[3pt]
  \textsuperscript{*}Equal contribution\quad
  \textsuperscript{\ensuremath{\ddagger}}Project leads%
}
\kernelrankprojectlink{https://kernelrank.github.io/}{Project Website}
\vspace{3pt}
\begin{minipage}{\linewidth}
\centering
\includegraphics[width=\linewidth]{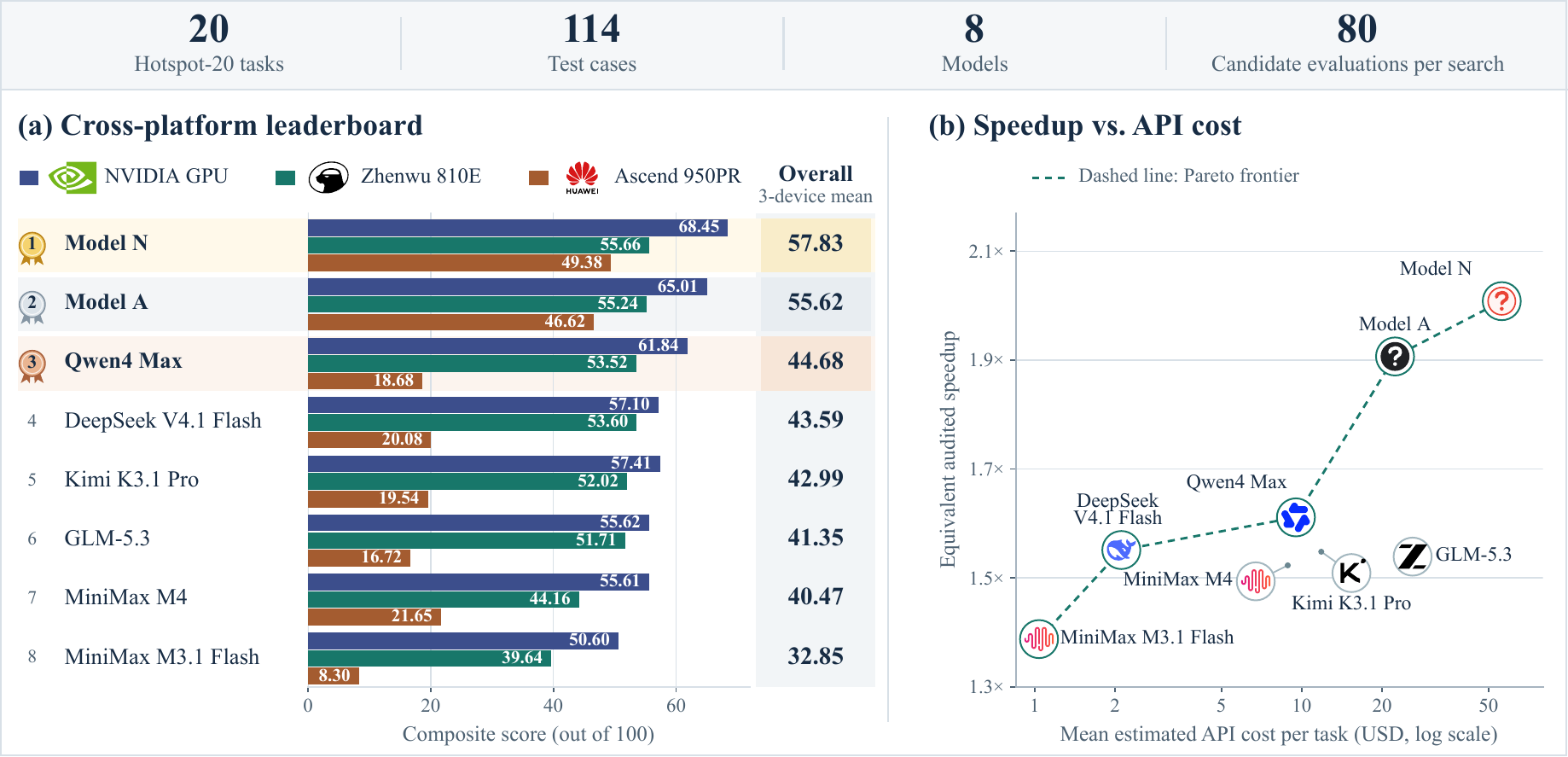}
\captionsetup{font=footnotesize,hypcap=false}
\captionof{figure}{\textbf{KernelRank at a glance.} (a) Operator optimization scores by accelerator and overall rank by the equally weighted mean across the three devices. (b) Equivalent audited speedup versus mean estimated API cost per task. The dashed line connects models on the Pareto frontier.}
\label{fig:teaser}
\end{minipage}\par
\vspace{0.1em}

{\color{KRFrame}\rule{\linewidth}{.45pt}\par}
\vspace{.2em}
\begin{abstract}
As AI applications demand more computation, faster kernels can reduce the cost of training and running models. Autonomous kernel optimization is a foundational capability for building efficient infrastructure for recursive self-improvement (RSI). Yet existing benchmarks offer limited evidence of how well large language models (LLMs) can autonomously optimize performance-critical kernels across accelerators under a common protocol. We introduce \textbf{KernelRank}, a benchmark for evaluating this capability in the context of RSI infrastructure. Hotspot-20 covers 20 kernel optimization tasks from language, image, and video workloads with 114 test cases. We evaluate eight LLMs on an NVIDIA GPU, Zhenwu 810E, and Ascend 950PR, with 80 counted candidate evaluations per search trajectory. For each search with a valid candidate, we independently retest the fastest eligible implementation against device-local PyTorch eager. Our results reveal substantial differences in optimization difficulty across platforms, with models facing the greatest challenges on Ascend. On all three platforms, operators from language models in Hotspot-20 achieve greater average latency savings than those from image and video models. Across devices, the largest gains come early in the search. On Ascend, Model~A leads at both 1M and 7M reported tokens per task, while Model~N leads after 80 candidate evaluations. Model~N also tops the cross-platform leaderboard with 57.83 points out of 100. Model~A achieves a comparable overall speedup at about 40\% of Model~N's estimated API cost. These findings highlight the importance of evaluating both the performance gains and the resources required to achieve them across hardware platforms.
\end{abstract}

\end{kernelrankfrontmatter}
\begingroup
\renewcommand{\thefootnote}{\ensuremath{\dagger}}
\footnotetext[1]{Corresponding author: Yu Li at
  \href{mailto:yu.li.sallylee@gmail.com}{yu.li.sallylee@gmail.com}.}
\endgroup
\section{Introduction}
Can large language models (LLMs) help improve the computational infrastructure used to train and run AI models? Autonomous kernel optimization is one of the foundational capabilities needed to build more efficient infrastructure for recursive self-improvement (RSI).

Text, image, and video models repeatedly execute operators such as matrix multiplication, normalization, and attention. Even small savings per call can add up. Consider attention over sequences of different lengths. A correct kernel must identify which tokens can attend to one another. Its speed depends on how it moves data and divides work across the device~\citep{flashattention}. The best implementation can therefore vary across accelerators.

LLMs can use feedback from the target device to refine these choices. A numerical mismatch can point to an indexing error, and a slow but correct result can motivate a change in memory access or work scheduling. KernelBench established how to check the correctness and speed of generated kernels against a PyTorch reference~\citep{kernelbench}. K-Search uses an explicit search strategy to guide successive revisions~\citep{ksearch}, and AscendGYM studies how the resources spent optimizing existing kernels affect comparisons among models and harnesses~\citep{ascendgym}. How much progress do models make per candidate or per token under a common feedback protocol? How much of that speedup survives independent retesting?

\textbf{KernelRank} evaluates autonomous kernel optimization as a foundational capability for RSI infrastructure. Given an operator specification and a PyTorch eager reference, each model writes native code and uses device feedback to choose its next experiment. Searches run separately on each platform with its native tools and local eager baseline.

KernelRank makes three contributions.
\begin{enumerate}
\setlength{\itemsep}{2pt}
\setlength{\parsep}{0pt}
\item \textbf{A shared native-operator suite.} Hotspot-20 covers basic operators, composite operators, and fused subgraphs from language, image, and video workloads. All three platforms share the same 20 tasks and 114 fixed test cases.
\item \textbf{A harness for autonomous kernel optimization.} Our harness returns device feedback over 80 counted candidate evaluations per search. We track progress by candidate count and token use, then independently retest the fastest eligible implementation against device-local PyTorch eager.
\item \textbf{A matched cross-platform evaluation.} We compare eight large language models on an NVIDIA GPU, Zhenwu 810E, and Ascend 950PR across 480 search trajectories. We report correctness, latency savings, and estimated API cost.
\end{enumerate}

Our benchmark reveals three key findings. \textbf{(1)~The difficulty of kernel optimization varies substantially across hardware platforms.} Models achieve comparable candidate pass rates on the NVIDIA GPU and Zhenwu, yet obtain larger speedups on the NVIDIA GPU. On Ascend, compilation errors, runtime failures, and incorrect outputs remain major challenges. \textbf{(2)~Optimization gains vary across workload types.} On all three platforms, average latency savings in Hotspot-20 are highest for language model operators, followed by image and then video operators. \textbf{(3)~The choice of search budget reveals different model strengths.} On average, the first 20 evaluations capture most of the latency savings achieved after 80 evaluations on each platform. On Ascend, Model~A leads at both 1M and 7M reported tokens per task, while Model~N leads after 80 candidate evaluations. Model~N ranks first overall with 57.83 points. Despite their similar overall speedups (\speed{1.91} vs.\ \speed{2.01}), Model~A has about 40\% of Model~N's estimated API cost.

\section{Related Work}
\paragraph{Evaluating kernel correctness and performance.}
KernelBench tests whether a generated implementation passes a numerical check and exceeds a specified speedup over PyTorch eager~\citep{kernelbench}. TritonBench evaluates operator generation in Triton, while FlashInfer-Bench connects inference workloads to kernel definitions and executable tests~\citep{tritonbench,flashinfer}. KernelBenchX finds that iterative repair can increase correctness even as average speedup falls~\citep{kernelbenchx}. A different choice is to compare execution time with a hardware target. SOL-ExecBench estimates such limits for GPU workloads, and CANN Bench and its successor use hardware-anchored performance measures on Ascend~\citep{sol,cannbench,cannbench2}. KernelRank uses device-local PyTorch eager as its baseline to measure the latency saved by replacing the reference implementation.

\begin{table}[!tp]
\centering\footnotesize
\caption[Hardware coverage and evaluation protocols in related studies.]{\textbf{Hardware coverage and evaluation protocols in related studies.} \protect\checkmark\ indicates explicit reporting, and a dash indicates an unspecified feature. Task counts follow the units used in each study.}
\label{tab:benchmarks}
\setlength{\tabcolsep}{2.1pt}
\renewcommand{\arraystretch}{1.0}
\begin{tabularx}{\linewidth}{@{}>{\raggedright\arraybackslash}Xrcccccc l@{}}
\toprule
\multirow{2}{*}[-6.5pt]{Study} & \multirow{2}{*}[-6.5pt]{Tasks} & \multicolumn{3}{c}{Platforms} & \multicolumn{3}{c}{Evaluation protocol} & \\
\cmidrule(lr){3-5}\cmidrule(lr){6-8}
& & \shortstack{NVIDIA\\GPU} & \shortstack{Zhenwu\\PPU} & \shortstack{Ascend\\NPU} & \shortstack{Multiple\\models} & \shortstack{Iterative\\feedback} & \shortstack{Final\\retest} & Budget \\
\midrule
KernelBench~\citep{kernelbench}       & 250 & \checkmark & -- & -- & \checkmark & \checkmark & -- & 10 turns (refinement) \\
MultiKernelBench~\citep{multikernel}  & 285 & \checkmark & -- & \checkmark & \checkmark & -- & -- & -- \\
SOL-ExecBench~\citep{sol}              & 235 & \checkmark & -- & -- & -- & \checkmark & -- & -- \\
K-Search~\citep{ksearch}               & 4 (main study) & \checkmark & -- & -- & -- & \checkmark & -- & 120 evals \\
KernelGenBench~\citep{kernelgen}       & 110 (cross-chip) & \checkmark & -- & -- & \checkmark & \checkmark & -- & 30 min \\
CANN Bench 2~\citep{cannbench2}         & 60 & -- & -- & \checkmark & -- & -- & -- & -- \\
AscendGYM~\citep{ascendgym}             & 48 (17 evaluated) & -- & -- & \checkmark & \checkmark & \checkmark & \checkmark & 10M, 20M, 50M tokens \\
\midrule
\textbf{KernelRank}                   & \textbf{20} & \checkmark & \checkmark & \checkmark & \checkmark & \checkmark & \checkmark & \textbf{80 evals} \\
\bottomrule
\end{tabularx}
\par\nointerlineskip\vspace{3pt}%
\vbox{\hsize=\linewidth
\footnotesize\raggedright
\textit{Note.} Budget units vary by study. AscendGYM reports per-task token checkpoints. KernelRank caps each search at 80 evaluations.
\par}
\end{table}

\paragraph{A harness for autonomous kernel optimization.}
An optimization harness manages the search loop, including which feedback the model receives and how the next candidate is proposed. ShinkaEvolve chooses parent programs and filters proposed changes during program evolution~\citep{shinka}. K-Search separates planning from implementation and retains information about promising directions in a search tree~\citep{ksearch}. At the level of a repository, ISO-Bench gives coding agents an inference bottleneck and evaluates the patches they produce, while AscendInfraBench includes engineering tasks spanning training and serving~\citep{isobench,ascendinfra}. TritonGym gives GPU coding agents a common set of tools for compiling, verifying, and refining Triton kernels, enabling comparisons across workflow designs~\citep{tritongym}. AscendGYM evaluates model--harness pairs and also compares individual models under a common harness. It revalidates the selected implementation and measures improvement in relation to token expenditure~\citep{ascendgym}. KernelRank uses a dedicated harness for autonomous kernel optimization. It gives every model the same evaluation and feedback protocol while leaving the optimization strategy to the model. Search histories let us compare progress by candidate count and reported token use.

\paragraph{Evaluating across accelerator platforms.}
MultiKernelBench broadens kernel generation to GPU, NPU, and TPU platforms~\citep{multikernel}. KernelGenBench holds a common Triton target across six platforms to study transfer across chips~\citep{kernelgen}. KernelRank runs separate native-code searches for the same operator contracts across two CUDA-style environments and Ascend C. Each search uses a device-local eager baseline, and an independent retest checks the selected kernel on its target. Table~\ref{tab:benchmarks} summarizes the hardware coverage and evaluation protocols of these benchmarks.

\begin{figure}[!t]
\centering
\includegraphics[width=.96\linewidth]{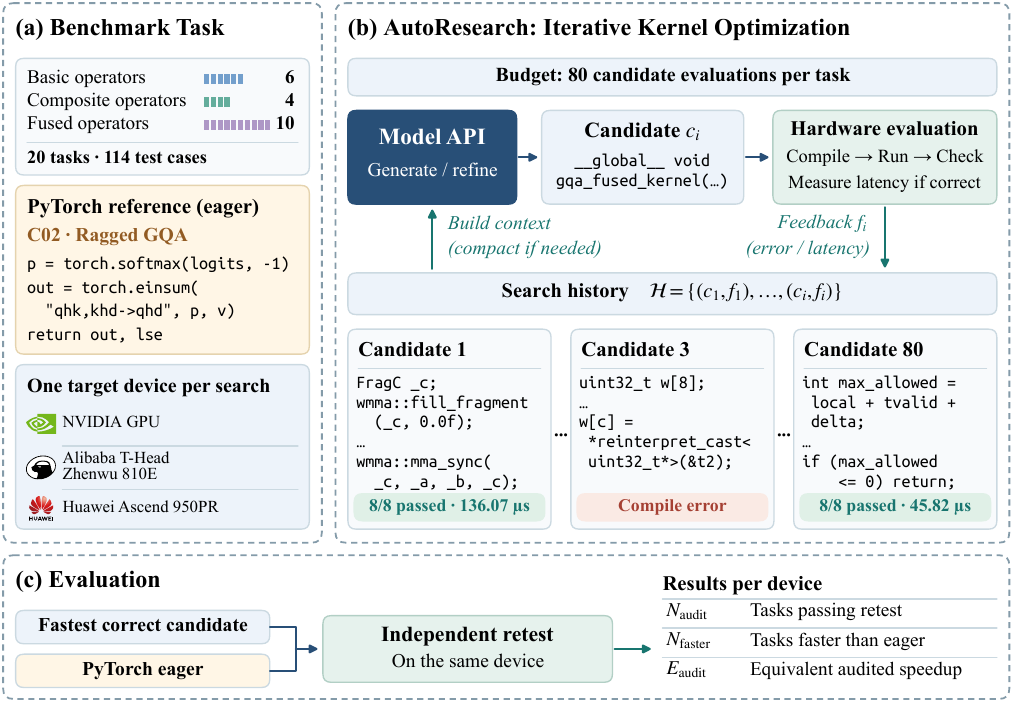}
\caption{\textbf{KernelRank evaluation workflow on Hotspot-20.} For ragged grouped-query attention, the model submits native source and receives either a diagnostic or a timing. The judge selects the fastest eligible source from the entire history for a fresh comparison with eager. The three cards in (b) are excerpts from one 80-candidate search on the NVIDIA GPU.}
\label{fig:method}
\end{figure}

\section{KernelRank}
\label{sec:method}
KernelRank holds the operator specification and test inputs fixed across platforms, while each platform supplies the native toolchain and eager baseline. Each search pairs one task with one model and one target device. The model iteratively revises its code based on the feedback from a separate evaluation worker. Figure~\ref{fig:method} follows this process from the initial task to the independent retest.

\subsection{From workloads to operator contracts}
Hotspot-20 comprises 20 tasks drawn from recurring computations in language, image, and video models. The tasks cover six basic operators (30 test cases), four composite operators (27 test cases), and ten fused subgraphs (57 test cases). These tasks span different implementation decisions. Dense matrix multiplication provides a basic example with a familiar specification. Paged attention is a composite task that must map logical sequence positions to a physically paged cache~\citep{pagedattention}. A fused task such as residual addition followed by RMS normalization~\citep{rmsnorm} gives the model an opportunity to combine operations that the eager reference executes separately.

Each task specifies an operator contract with a callable entry point, a PyTorch reference, and numerical comparison rules for each output. The task pack also provides recipes for constructing the test cases. The recipes fix shapes, values, strides, and storage offsets. For example, ragged grouped-query attention (C02) takes packed query, key, and value tensors plus offsets delimiting each sequence. As in grouped-query attention~\citep{gqa}, multiple query heads share a key/value head, and each query may attend only to the part of its sequence allowed by the causal mask. The implementation must return both the weighted values and a base-two log-sum-exp. We check both outputs for each of the eight sequence configurations.

The test cases come from three kinds of evidence. Local profiles provide attributable device-time measurements for 15 cases. Published SOL-ExecBench and CANN records account for 88 and five cases, respectively, including FlashInfer workloads among the SOL-ExecBench records~\citep{soldata,flashinfer,canncases}. The remaining six cases use documented adaptations with partly inferred shapes or layouts. Appendix~\ref{sec:tasks} traces these sources to individual tasks.

\subsection{Autonomous kernel optimization with device feedback}
For each task, we provide the PyTorch eager reference implementation, the operator contract, and instructions for building code on the target platform. In each round, the model generates and submits a candidate as a single Python code block containing the required entry point and the native kernel source it proposes. The Python code handles dispatch, tensor views, shapes, and allocation. The task requires the operator arithmetic in CUDA C++ on the NVIDIA GPU, SDK-compatible CUDA C++ on Zhenwu 810E, or Ascend C on Ascend 950PR. Each task starts with a fresh search history. The model chooses the algorithm and all source edits, and the judge returns the results of executing each submission. Model weights remain fixed throughout the search.

The worker builds the submitted module and checks its outputs against the reference. Only candidates that pass all cases proceed to timing. The resulting diagnostic or timing enters the conversation with the source that produced it. Thus a slower revision or a compilation failure remains available to inform the next attempt. The controller retains the trajectory even when earlier context must be compacted to fit a request.

We compare how much each model improves after the same number of opportunities for device feedback. The candidate budget therefore counts distinct source implementations that receive a verdict. Compilation failures, contract violations, runtime failures, and incorrect outputs all consume candidate budget. Repeated submissions, replies without a usable candidate, infrastructure retries, and judge-initiated timing checks are recorded separately and do not count toward the candidate budget. We also log API requests and their reported token usage, so equal candidate counts can be compared with the inference each model spent to reach them.

\subsection{Measuring and selecting an implementation}
A candidate becomes eligible for selection only after satisfying the contract on every prescribed case. Under the warm-timing protocol the worker uses ten warm-ups and three batches of twenty device-event measurements per case. The worker prepares fresh input storage outside the timed interval. The measurement includes any setup and dispatch inside the submitted operator. The worker takes the median per case. It can retime a close candidate and the incumbent together when their difference is within the timing noise estimate.

Selection uses the best eligible source encountered anywhere in the search. In the C02 example in Figure~\ref{fig:method}, DeepSeek's first candidate passes in 136.07\,$\mu$s on the NVIDIA GPU. Its third fails to compile. Its eightieth passes in 45.82\,$\mu$s, but an earlier candidate had already reached 44.06\,$\mu$s. That earlier source is selected. A fresh worker measures it at 44.36\,$\mu$s against 1,190.79\,$\mu$s for eager, a retested \speed{26.84}. The retest uses the original public inputs.

\subsection{Suite scores, search curves, and cost}
We give each task equal weight. For a passing implementation of task $i$, we take the geometric mean of the latency ratios across its $n_i$ cases,
\begin{equation}
 r_i=\left(\prod_{j=1}^{n_i}\frac{t^{\rm eager}_{ij}}{t^{\rm candidate}_{ij}}\right)^{1/n_i},
\end{equation}
where both times are medians from the same measurement stage. Across tasks we ask how much of each reference latency a user could save by adopting a correct improvement and retaining eager otherwise. Thus a passing task contributes $\max(0,1-1/r_i)$ and a task without a passing implementation contributes zero. A slow but correct kernel can still earn correctness points. A \speed{2} replacement saves half that task's latency. Moving from \speed{20} to \speed{40} saves only another 2.5 percentage points on that task.

Let $b_i(k)$ be the best eligible speedup through evaluation $k$, or 1 if none beats eager. Mean savings are
\begin{equation}
 L_{\rm search}(k)=\frac{1}{20}\sum_{i=1}^{20}\left(1-\frac{1}{b_i(k)}\right).
 \label{eq:search}
\end{equation}
\Needspace{4\baselineskip}
Each task retains its best eligible result so far. A slower or failed revision therefore leaves the curve unchanged. We plot $E(L)=1/(1-L)$, the equivalent speedup for mean savings $L$. This is the harmonic mean of the 20 task speedups after eager fallback. For example, 50\% mean savings corresponds to \speed{2}. The token curve uses the same rule but admits a candidate only when its cumulative reported input and output tokens fit the per-task allowance. For each model and device we stop at the smallest final reported expenditure among its 20 tasks or the plotted limit. 

For the final leaderboard, $L_{\rm audit}$ averages the independently retested task savings over the same fixed denominator of 20. Let $N_{\rm audit}$ count tasks passing this retest and $N_{\rm first}$ count tasks whose first counted submission passes. We score a model on each device as
\begin{equation}
 S_{\rm device}=80L_{\rm audit}+0.75N_{\rm audit}+0.25N_{\rm first}.
 \label{eq:audit}
\end{equation}
The 80 performance points reward the magnitude of usable improvements. Of the 20 correctness points, 15 reward final correctness and five reward a working first submission. The main score is the unweighted mean of the three device scores. We report equivalent audited speedup $E_{\rm audit}=E(L_{\rm audit})$ for each device. The cost frontier applies $E$ to the average audited savings across devices. The per-task plots retain measured ratios below one.

\section{Experiments and Results}
\label{sec:experiments}
\subsection{Experimental Setup}
We run 480 independent kernel optimization searches, one for each combination of eight models, 20 tasks, and three devices. Each search allows 80 counted candidate evaluations. We hold the task specification and public test cases fixed across platforms. Models write CUDA C++ for the NVIDIA GPU, SDK-compatible CUDA C++ for Zhenwu 810E, and Ascend C for Ascend 950PR. On each device, we measure speedup relative to its own PyTorch eager implementation. Appendix~\ref{sec:artifacts} lists the reasoning settings for each model.

\subsection{Leaderboard and API Cost}
Model~N leads the overall ranking with 57.83 points, followed by Model~A with 55.62 and Qwen4 Max with 44.68 (Figure~\ref{fig:teaser}(a)). Model~N also ranks first on each device (Appendix~\ref{sec:additional-results}, Figures~\ref{fig:leaderboard-gpu}--\ref{fig:leaderboard-ascend}). Almost all of Model~N's lead over Model~A comes from latency savings. Their correctness scores differ by just 0.08 points.

The leaderboard excludes API cost. Figure~\ref{fig:teaser}(b) pairs each model's equivalent retested speedup with its estimated cost per task across the three devices. The dashed line connects models for which no cheaper alternative achieves the same or greater speedup. Moving along this frontier, even a modest speedup gain can be costly. Model~A achieves \speed{1.91} at \$22.34 per task, about 40\% of the estimated \$56.06 per task for Model~N at \speed{2.01}. At the lower end, DeepSeek V4.1 Flash achieves \speed{1.55} for \$2.11, close to Qwen4 Max at \speed{1.61} for \$9.51. Estimates use list prices and observed cache behavior after stabilization (Appendix~\ref{sec:artifacts}).

\subsection{Kernel Optimization Across Hardware Platforms}
\begin{table}[!t]
\centering\small
\caption{\textbf{Independent retest results by model and device.} Pass and Faster count tasks out of 20. Faster requires a passing candidate that strictly beats device-local PyTorch eager. Eq. speedup aggregates all 20 tasks and uses a \speed{1} fallback for tasks without a speedup.}
\label{tab:cross-platform-retests}
\begin{tabular*}{\linewidth}{@{\extracolsep{\fill}}l*{3}{rrr}@{}}
\toprule
& \multicolumn{3}{c}{NVIDIA GPU} & \multicolumn{3}{c}{Zhenwu 810E} & \multicolumn{3}{c}{Ascend 950PR} \\
\cmidrule(lr){2-4}\cmidrule(lr){5-7}\cmidrule(lr){8-10}
Model & Pass & Faster & Eq. speedup & Pass & Faster & Eq. speedup & Pass & Faster & Eq. speedup \\
\midrule
Model~N & 20 & 20 & \speed{2.62} & 20 & 15 & \speed{1.84} & 19 & 13 & \speed{1.76} \\
Model~A & 20 & 20 & \speed{2.42} & 20 & 15 & \speed{1.83} & 20 & 14 & \speed{1.63} \\
Qwen4 Max & 18 & 17 & \speed{2.34} & 19 & 14 & \speed{1.79} & 11 & 5 & \speed{1.14} \\
DeepSeek V4.1 Flash & 19 & 16 & \speed{1.99} & 19 & 14 & \speed{1.79} & 13 & 4 & \speed{1.14} \\
Kimi K3.1 Pro & 18 & 17 & \speed{2.06} & 20 & 13 & \speed{1.69} & 11 & 6 & \speed{1.16} \\
GLM-5.3 & 19 & 17 & \speed{1.99} & 18 & 14 & \speed{1.82} & 11 & 4 & \speed{1.11} \\
MiniMax M4 & 19 & 17 & \speed{2.03} & 19 & 12 & \speed{1.56} & 11 & 6 & \speed{1.20} \\
MiniMax M3.1 Flash & 18 & 17 & \speed{1.82} & 18 & 9 & \speed{1.47} & 4 & 2 & \speed{1.07} \\
\bottomrule
\end{tabular*}
\end{table}

\begin{figure}[!t]
\centering
\includegraphics[width=\linewidth]{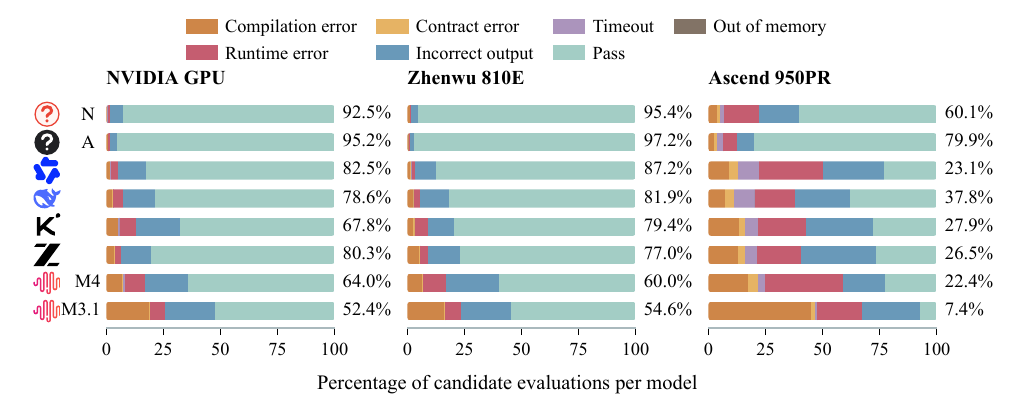}
\caption{\textbf{Candidate outcome breakdowns for the NVIDIA GPU, Zhenwu 810E, and Ascend 950PR.} Each model contributes 1,600 evaluations on each device. The percentage beside each bar gives the candidate pass rate.}
\label{fig:candidate-outcomes}
\end{figure}

\paragraph{From correctness to speedup.}
Of 160 model--task pairs per device, 151 pass independent retesting on the NVIDIA GPU and 153 on Zhenwu, yet 141 beat eager on the GPU compared with 106 on Zhenwu (Table~\ref{tab:cross-platform-retests}). On Ascend, 100 pass and 54 beat eager. Only 49 pairs beat eager on all three devices. Among the 141 pairs that beat eager on the GPU, 105 also do so on Zhenwu and 53 on Ascend. Of the 36 pairs that lose their speed advantage on Zhenwu, 30 still pass the retest. On Ascend, 51 of the 88 pairs that lose their speed advantage yield no implementation that passes the retest. Across all 160 pairs, mean savings correspond to equivalent speedups of \speed{2.13} on the NVIDIA GPU, \speed{1.71} on Zhenwu, and \speed{1.24} on Ascend. Each comparison reflects the device, its toolchain, and its local eager baseline.

\Needspace{6\baselineskip}
\paragraph{Access to timing feedback.}
Models receive timing feedback less often on Ascend (Figure~\ref{fig:candidate-outcomes}). Only 35.6\% of candidates pass and receive timing feedback, compared with 76.7\% on the NVIDIA GPU and 79.1\% on Zhenwu. Compilation and runtime errors alone consume 34.0\% of the Ascend budget, and another 22.8\% of candidates return incorrect outputs. In these rounds, models must rely on diagnostics to guide the next revision.

\paragraph{The same operator on three platforms.}
On ragged grouped-query attention (C02), fusing operations can reduce the intermediate data that eager stores for each sequence. All eight models beat eager on the NVIDIA GPU and Zhenwu, with retested speedups of \speed{22.97}--\speed{28.21} and \speed{9.22}--\speed{16.85}, respectively. On Ascend, only four pass, with speedups of \speed{1.10}--\speed{8.34}.

Some Ascend tasks still offer substantial room for improvement. On paged multi-head latent attention (C03), which uses DeepSeek-V2's compressed key/value representation~\citep{mla}, the best of five passing models reaches \speed{44.12}. Appendix~\ref{sec:additional-results} reports per-task speedups and coverage by operator family (Figures~\ref{fig:audit-heatmap} and~\ref{fig:coverage-family}).

\subsection{Optimization Gains Across Workloads}
\begin{table}[!t]
\centering\small
\caption{\textbf{Mean latency savings by workload in independent retests.} Model--task pairs count equally. Pairs without a speedup contribute zero. Bold marks the highest mean on each device.}
\label{tab:workload-savings}
\begin{tabular*}{\linewidth}{@{\extracolsep{\fill}}lcrrr@{}}
\toprule
Workload & Tasks & NVIDIA GPU & Zhenwu 810E & Ascend 950PR \\
\midrule
Language models & 9 & \textbf{66.6\%} & \textbf{59.8\%} & \textbf{34.9\%} \\
Image generation and editing & 7 & 51.8\% & 33.8\% & 7.2\% \\
Video generation & 4 & 25.2\% & 14.2\% & 5.2\% \\
\bottomrule
\end{tabular*}
\end{table}

We group tasks by their use in language models (9), image generation and editing (7), and video generation (4). Appendix~\ref{sec:tasks} lists the source of each task.

On every device, mean latency savings are highest for language tasks, followed by image and then video tasks (Table~\ref{tab:workload-savings}). On the NVIDIA GPU, a larger share of model--task pairs beat eager for image tasks (55/56) than for language tasks (61/72). Yet the large gains on attention operators such as C02 help language tasks save more time on average (66.6\% vs.\ 51.8\%).

Video tasks illustrate a different challenge. On Zhenwu, all 32 model--task pairs pass, but only nine beat eager. On Ascend, just four beat eager. With only four video tasks in the suite, the range of operators is limited. The averages therefore describe operator latency and cannot predict end-to-end model speedups (Appendix~\ref{sec:additional-results}, Figures~\ref{fig:workloads-gpu}--\ref{fig:workloads-ascend} and Table~\ref{tab:workload-counts}).

\subsection{How Search Budgets Affect Optimization}
\begin{figure}[!t]
\centering
\includegraphics[width=\linewidth]{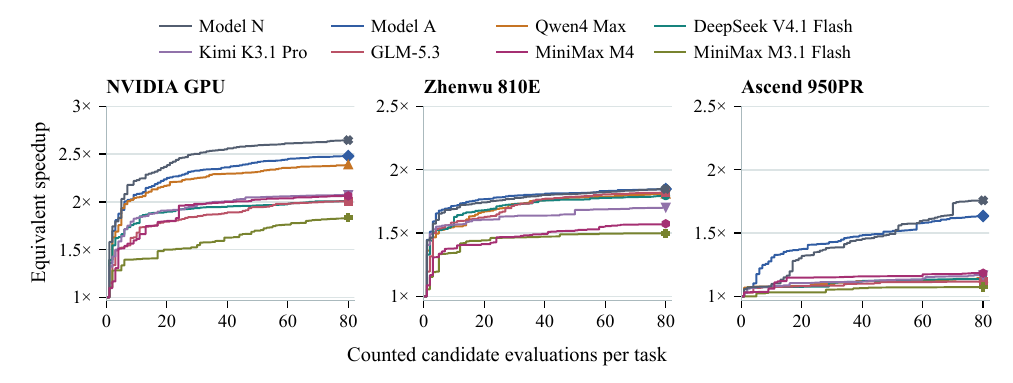}
\caption{\textbf{Equivalent speedup over 20 tasks at each counted candidate budget.} Each task retains its fastest eligible implementation seen so far, with eager as the fallback. The vertical axes extend to \speed{3} on the NVIDIA GPU and \speed{2.5} on Zhenwu and Ascend.}
\label{fig:accelerators}
\end{figure}

\paragraph{Early gains and diminishing returns.}
To measure how much of the final gain comes from the first 20 evaluations, we average the savings in Equation~\eqref{eq:search} across models at each budget (Figure~\ref{fig:accelerators}). On the NVIDIA GPU, mean savings rise from 48.1\% at evaluation 20 to 53.6\% at evaluation 80. On Zhenwu they rise from 37.9\% to 42.1\%, and on Ascend from 12.4\% to 19.3\%.

The first 20 evaluations capture about 90\% of the final mean savings on the NVIDIA GPU and Zhenwu, but only 64\% on Ascend. On the GPU and Zhenwu, searches already ahead of eager by evaluation 20 contribute about 61\% of the additional savings through evaluation 80 on each device. On Ascend, 75\% of these gains come from the 20 searches that first beat eager after evaluation 20. The selected kernels still beat eager on independent retest in 19 of these 20 searches. The last 20 evaluations add 1.6 percentage points to mean savings on Ascend, 0.8 on the GPU, and 0.5 on Zhenwu (Appendix~\ref{sec:additional-results}, Figures~\ref{fig:trajectories-gpu}--\ref{fig:trajectories-ascend}).

\begin{figure}[!t]
\centering
\includegraphics[width=\linewidth]{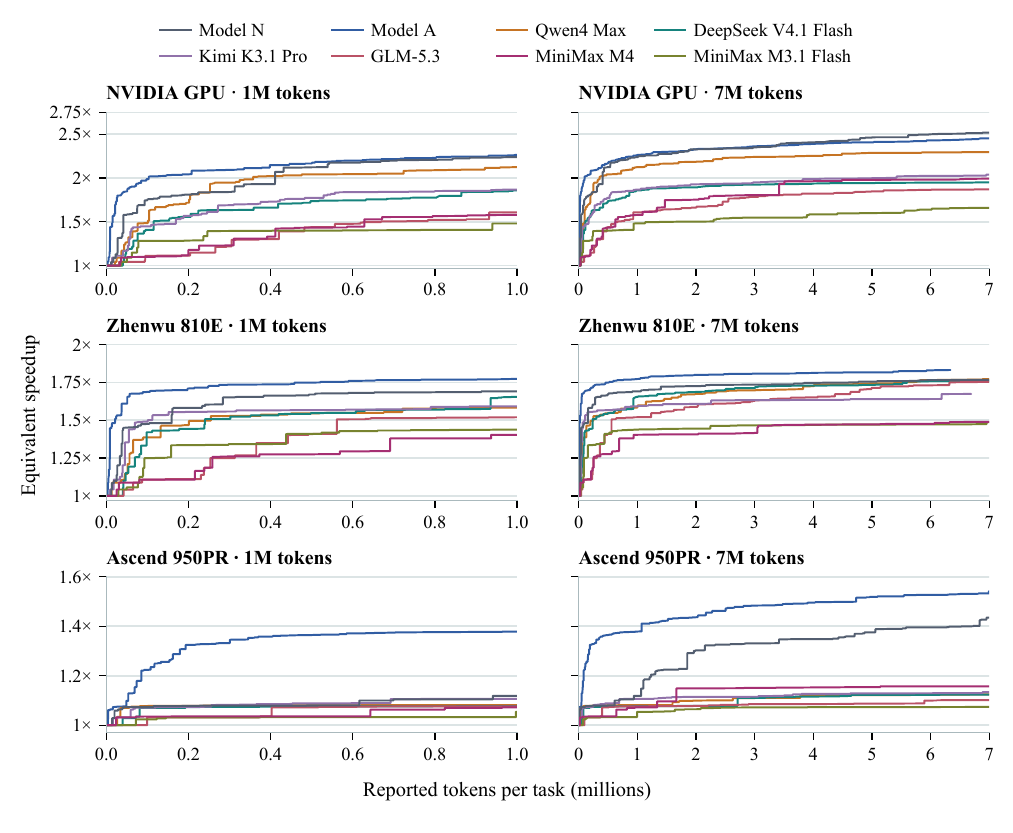}
\caption{\textbf{Equivalent speedup against cumulative reported input and output tokens per task.} The panels in each device row share a vertical scale. The left column shows the first million tokens in detail. Each curve extends to the smallest final reported-token count across that model's 20 tasks, within the panel limit.}
\label{fig:token-budget}
\end{figure}

\paragraph{Equal evaluations versus equal tokens.}
A fixed candidate budget gives each model the same number of opportunities for device feedback. The tokens needed to obtain that feedback vary across models, so comparing the same searches at equal token budgets can change the ranking.
\FloatBarrier
On Ascend, Model~A leads Model~N at one million reported tokens per task (\speed{1.38} vs.\ \speed{1.12}) and at seven million (\speed{1.54} vs.\ \speed{1.44}, Figure~\ref{fig:token-budget}). At seven million, Model~A averages 63.45 evaluated candidates per task and Model~N 42.40. By evaluation 80, both beat eager on 13 of 20 tasks, but Model~N leads in equivalent speedup (\speed{1.76} vs.\ \speed{1.64}). Model~N retains its lead on retest (\speed{1.76} vs.\ \speed{1.63}, Table~\ref{tab:cross-platform-retests}). On Zhenwu, both reach \speed{1.85} at evaluation 80.

\section{Conclusion}
KernelRank compares eight LLMs on 20 tasks across three accelerators. Language model operators yield the largest average latency savings on every platform. The first 20 evaluations capture about 90\% of the final mean savings on the NVIDIA GPU and Zhenwu and 64\% on Ascend. On Ascend, Model~A leads at both token checkpoints, but Model~N leads after 80 evaluations. Choosing a model to optimize kernels for RSI infrastructure therefore depends on the workload, device, search budget, and cost.
\clearpage

\bibliographystyle{icml2027}
\bibliography{reference}
\clearpage
\appendix
\section{Task inventory}
\label{sec:tasks}
\begin{table}[!h]
\centering\small\renewcommand{\arraystretch}{1.70}
\caption{\textbf{The 114 fixed configurations are distributed across 20 tasks.} Each task has equal weight in the suite score.}
\begin{tabularx}{\linewidth}{@{}llXr@{}}
\toprule
ID & Operator & Workload provenance & Cases \\
\midrule
B01 & Dense GEMM                  & Llama 3.1 attention output projection & 5 \\
B02 & Grouped GEMM                & CANN grouped matrix multiplication & 5 \\
B03 & Spatial convolution         & Stable Diffusion 1.x UNet & 5 \\
B04 & GroupNorm                   & Stable Diffusion 1.x UNet & 5 \\
B05 & Wan linear                  & Wan 2.2 video DiT projection & 5 \\
B06 & RMSNorm                     & Qwen3-30B-A3B affine normalization & 5 \\
\addlinespace
C01 & Paged GQA                   & Qwen3-30B-A3B decode & 8 \\
C02 & Ragged GQA                  & Qwen3-30B-A3B prefill & 8 \\
C03 & Paged MLA                   & DeepSeek-V3 decode & 8 \\
C04 & H3 attention                & MiniMax-H3 captured Q shapes and inferred layout & 3 \\
\addlinespace
F01 & Residual RMSNorm            & Qwen3-30B-A3B & 6 \\
F02 & Gated MLP                   & Gemma 3 gate and up projections with activation & 6 \\
F03 & Attention output projection & Kimi-K2 output reshape and projection & 6 \\
F04 & FLUX FFN                    & FLUX.1 feed-forward subgraph & 6 \\
F05 & Adaptive LayerNorm          & Stable Diffusion 3.5 conditional modulation & 6 \\
F06 & QK-normalized attention     & Stable Diffusion 3.5 attention subgraph & 6 \\
F07 & VAE residual subgraph       & Sana-Sprint convolution, normalization, and residual & 6 \\
F08 & Video RoPE attention        & Wan 2.2 video attention with three-axis RoPE & 6 \\
F09 & Variable-length attention   & Qwen-Image-Edit visual attention & 6 \\
F10 & Gate/up and SwiGLU          & MiniMax-H3 MLP shape inferred from token counts & 3 \\
\bottomrule
\end{tabularx}
\end{table}

The sources account for all 114 cases. Local A800 profiles provide device-time shares for 15 cases from Stable Diffusion convolution and GroupNorm (B03 and B04) and Wan projections (B05). Published SOL workload records account for 88 cases, including FlashInfer tasks~\citep{soldata,flashinfer}, and CANN grouped-matmul cases account for five~\citep{canncases}. Six cases come from two MiniMax-H3 tasks with partly inferred shapes or layouts.

Hotspot-20 retains the original three cases per task and adds 54 configurations across 18 tasks. Additions include ragged prefill with a key/value prefix, visual attention at equal token counts with different sequence boundaries, and non-aligned dimensions. The reference passed validation on A800 for all 114 cases. The task packs record input recipes and comparison rules.

\clearpage
\section{Model settings and measurement records}
\label{sec:artifacts}
Table~\ref{tab:run-configuration} lists each model's reasoning effort. Each task receives 80 distinct candidate evaluations at the reasoning setting listed for that model.
\begin{table}[!htbp]
\centering\small
\caption{\textbf{Evaluated models and reasoning effort.}}
\label{tab:run-configuration}
\begin{tabular}{@{}ll@{\qquad\qquad}ll@{}}
\toprule
Model & Reasoning effort & Model & Reasoning effort \\
\midrule
Model~N & \texttt{medium} & Kimi K3.1 Pro & \texttt{max} \\
Model~A & \texttt{medium} & GLM-5.3 & \texttt{max} \\
Qwen4 Max & \texttt{xhigh} & MiniMax M4 & \texttt{max} \\
DeepSeek V4.1 Flash & \texttt{max} & MiniMax M3.1 Flash & \texttt{max} \\
\bottomrule
\end{tabular}
\end{table}

\paragraph{Usage and price estimates.}
The token curves locate a counted candidate at the cumulative reported input plus output tokens used to reach it. Reported usage on an unsuccessful request still contributes to that total. Across models, the fraction of API attempts reporting both counts ranges from 64.9\% to 99.9\% on the NVIDIA GPU, 77.9\% to 97.4\% on Zhenwu, and 80.9\% to 93.9\% on Ascend.

For the cost frontier we use the archived per-task list-price estimate for each model and platform, then average the three dollar amounts with equal weight. The estimates use observed cache read rates during stable periods and account separately for uncached input, cache reads, cache writes where billed, and output tokens. For example, Model~N's NVIDIA GPU, Zhenwu, and Ascend estimates are \$62.23, \$63.52, and \$42.43; Figure~\ref{fig:teaser}(b) reports their mean, \$56.06. Table~\ref{tab:cost-accounting} gives the device estimates and their reporting coverage for every model.
\begin{table}[!htbp]
\centering\small
\caption{\textbf{API accounting for the cost frontier.} Cost is the estimated USD per task for a completed search. Usage coverage is the percentage of API attempts with both input and output counts.}
\label{tab:cost-accounting}
\begin{tabular*}{\linewidth}{@{\extracolsep{\fill}}lrrr rrr@{}}
\toprule
& \multicolumn{3}{c}{Estimated cost (USD/task)} & \multicolumn{3}{c}{Usage coverage (\%)} \\
\cmidrule(lr){2-4}\cmidrule(lr){5-7}
Model & NVIDIA GPU & Zhenwu & Ascend & NVIDIA GPU & Zhenwu & Ascend \\
\midrule
Model~N & 62.23 & 63.52 & 42.43 & 95.4 & 83.5 & 85.3 \\
Model~A & 20.17 & 20.00 & 26.86 & 99.9 & 94.7 & 85.5 \\
Qwen4 Max & 10.67 & 10.17 & 7.68 & 98.1 & 96.4 & 81.9 \\
DeepSeek V4.1 Flash & 2.52 & 1.99 & 1.82 & 64.9 & 77.9 & 80.9 \\
Kimi K3.1 Pro & 12.54 & 13.76 & 9.18 & 96.9 & 96.3 & 81.8 \\
GLM-5.3 & 25.89 & 23.65 & 28.45 & 72.5 & 81.0 & 83.9 \\
MiniMax M4 & 8.88 & 7.80 & 9.90 & 96.5 & 82.5 & 93.9 \\
MiniMax M3.1 Flash & 1.03 & 1.31 & 0.78 & 98.8 & 97.4 & 81.7 \\
\bottomrule
\end{tabular*}
\end{table}

\paragraph{Submission handling.}
One NVIDIA GPU search (MiniMax M4 on F04) was restarted with an explicit example of the required Markdown code fence after repeated replies contained source that the parser could not extract. We use the resulting 80-candidate trajectory. The cost comparison covers the recorded formal runs.

\paragraph{Endpoint records.}
The final-retiming protocol compares the selected candidate and its eager reference on the same retest card. On Zhenwu, 41 of the 160 endpoint records use follow-up summary records, including 40 passing retests. On Ascend, one passing endpoint (Kimi, F01) uses a confirmed follow-up summary. The final Ascend search records apply a 180-second candidate timeout criterion; the archived conversations preserve the feedback originally delivered to the models.

\par\noindent\begin{minipage}{\linewidth}
\section{Additional experimental results}
\label{sec:additional-results}
\subsection{Device leaderboards}
The three panels below apply Equation~\eqref{eq:audit} separately on each device. Figure~\ref{fig:teaser}(a) gives the corresponding three-device average.\par\smallskip
{\centering\small
  \textcolor[HTML]{2673AE}{\rule{1.1em}{.55em}}\enspace Latency savings (80 pts)
  \qquad
  \textcolor[HTML]{F5B553}{\rule{1.1em}{.55em}}\enspace Correctness (20)\par}
\begin{alignedfigure}
\centering
\includegraphics[width=.78\linewidth]{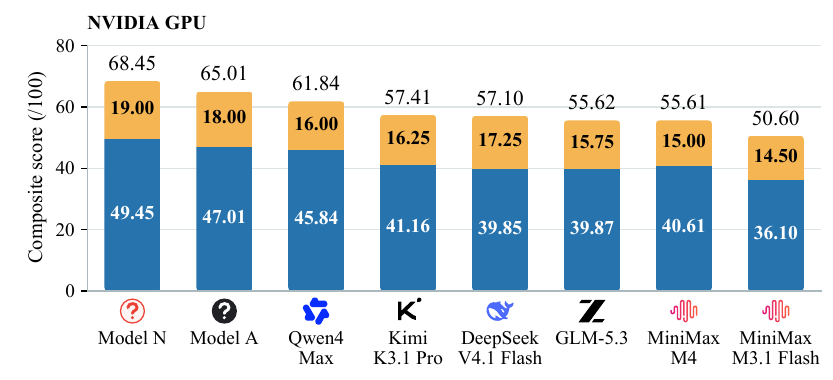}
\caption{\textbf{NVIDIA GPU leaderboard.} Stacked bars show latency-savings points and correctness points.}
\label{fig:leaderboard-gpu}
\end{alignedfigure}

\end{minipage}\par
\begin{alignedfigure}
\centering
\includegraphics[width=.78\linewidth]{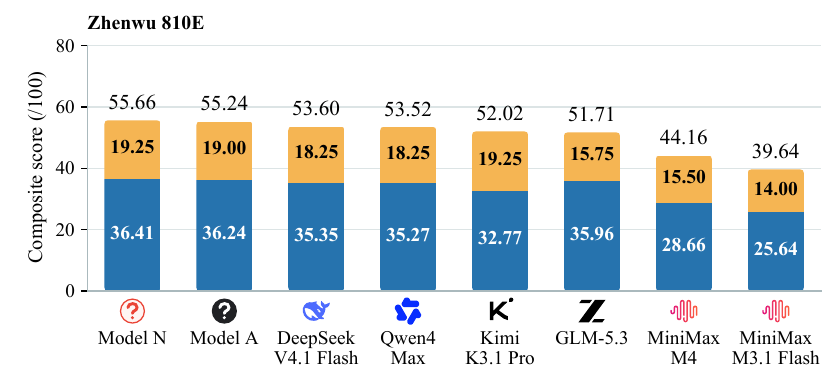}
\caption{\textbf{Zhenwu 810E leaderboard.} Stacked bars show latency-savings points and correctness points.}
\label{fig:leaderboard-ppu}
\end{alignedfigure}

\begin{alignedfigure}
\centering
\includegraphics[width=.78\linewidth]{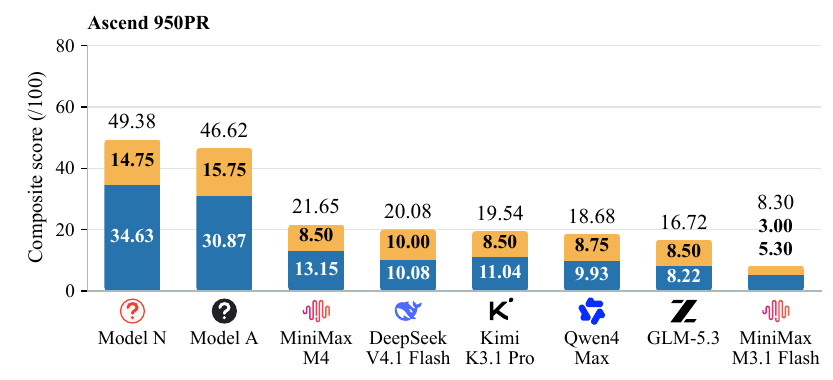}
\caption{\textbf{Ascend 950PR leaderboard.} Stacked bars show latency-savings points and correctness points.}
\label{fig:leaderboard-ascend}
\end{alignedfigure}

\noindent\begin{minipage}{\linewidth}
\subsection{Task-level retest speedups}
\begin{alignedfigure}
\centering
\includegraphics[width=\linewidth]{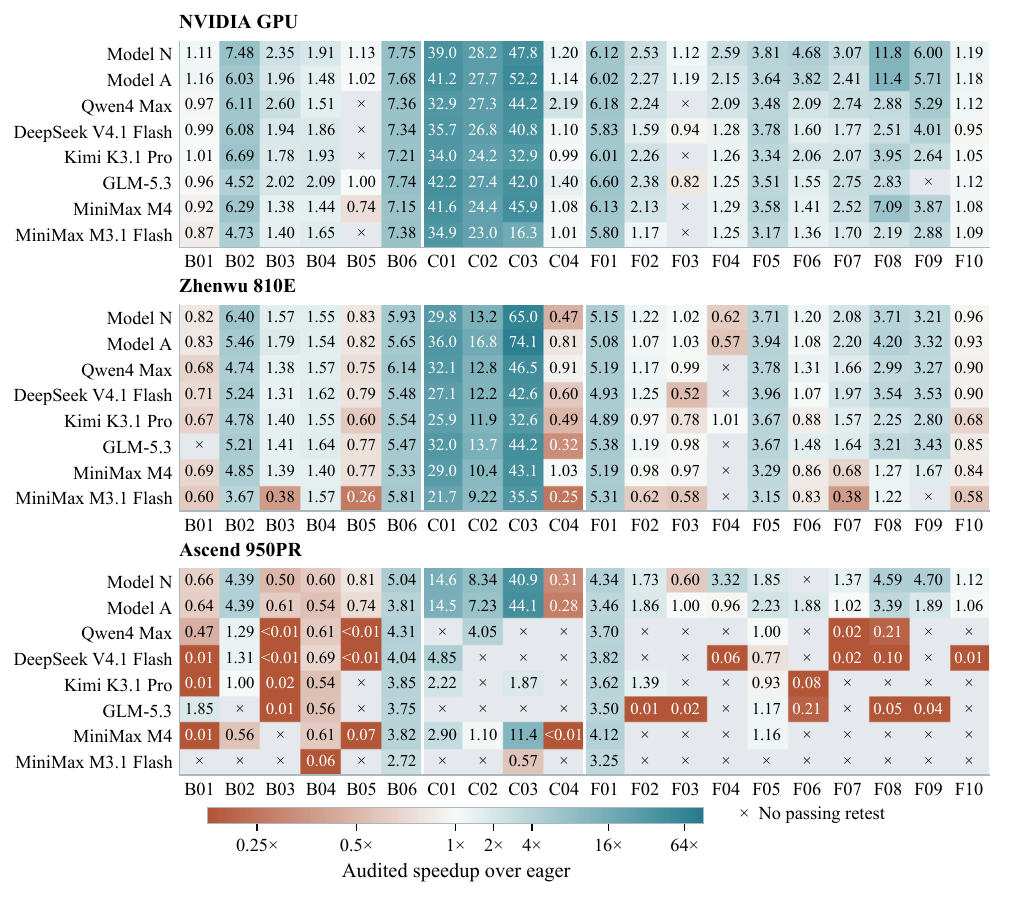}
\caption{\textbf{Independent retest speedup for each model, task, and device.} Each cell gives the measured speedup over device-local eager. Blue indicates a gain, warm shading a slowdown, and a cross the absence of a passing retest. Values below one are shown before eager fallback.}
\label{fig:audit-heatmap}
\end{alignedfigure}

\end{minipage}

\noindent\begin{minipage}{\linewidth}
\subsection{Coverage by task family}
\begin{alignedfigure}
\centering
\includegraphics[width=\linewidth]{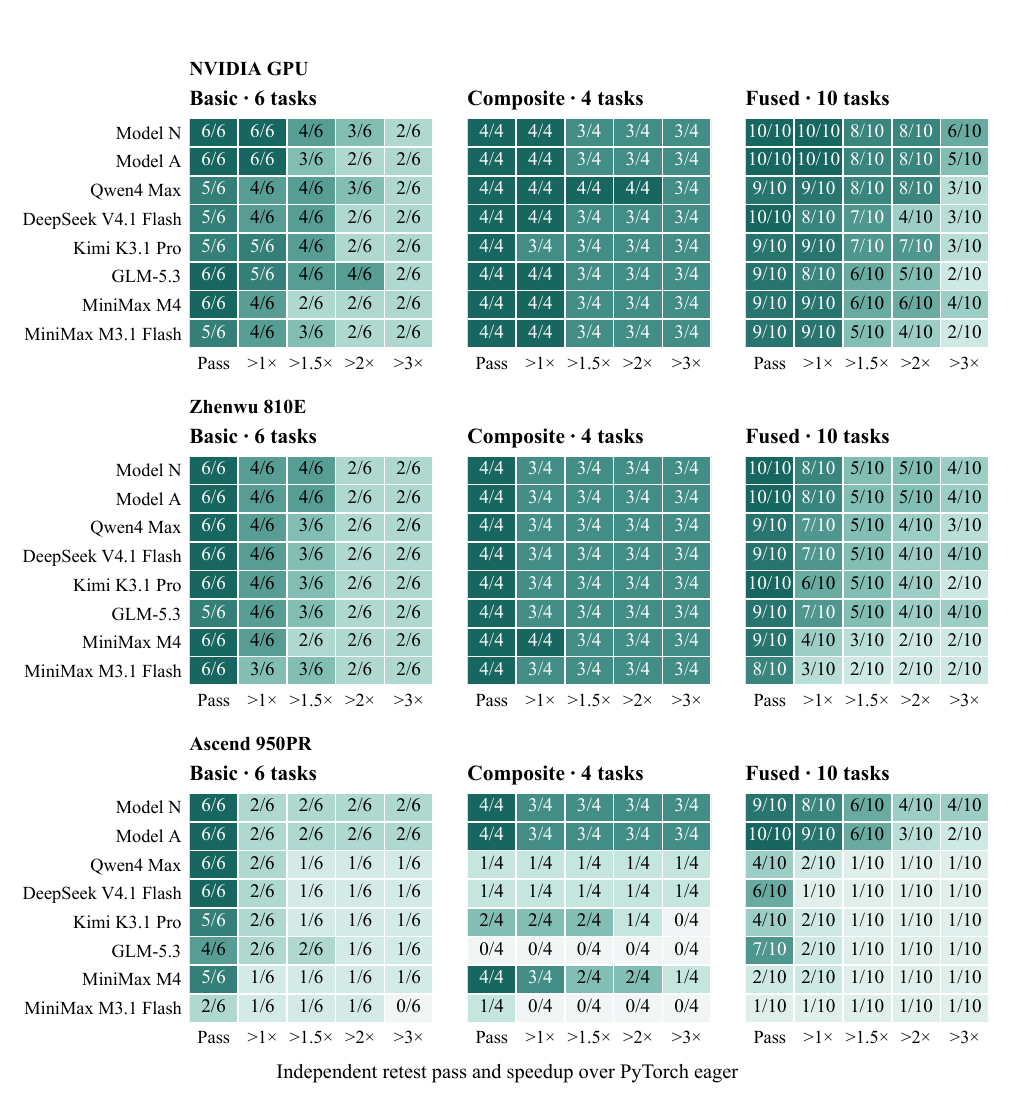}
\caption{\textbf{Retest coverage by task family and speedup threshold.} Across models, 40 of 48 basic-operator retests pass on Ascend and 14 beat eager. For fused operators the counts are 43 and 27 out of 80.}
\label{fig:coverage-family}
\end{alignedfigure}

\end{minipage}

\noindent\begin{minipage}{\linewidth}
\subsection{Retest speedups by workload}
Figures~\ref{fig:workloads-gpu}--\ref{fig:workloads-ascend} use the same task order. Bar heights show measured speedups on a base-2 logarithmic scale. The axis range varies by device.
\begin{alignedfigure}
\centering
\includegraphics[width=.86\linewidth]{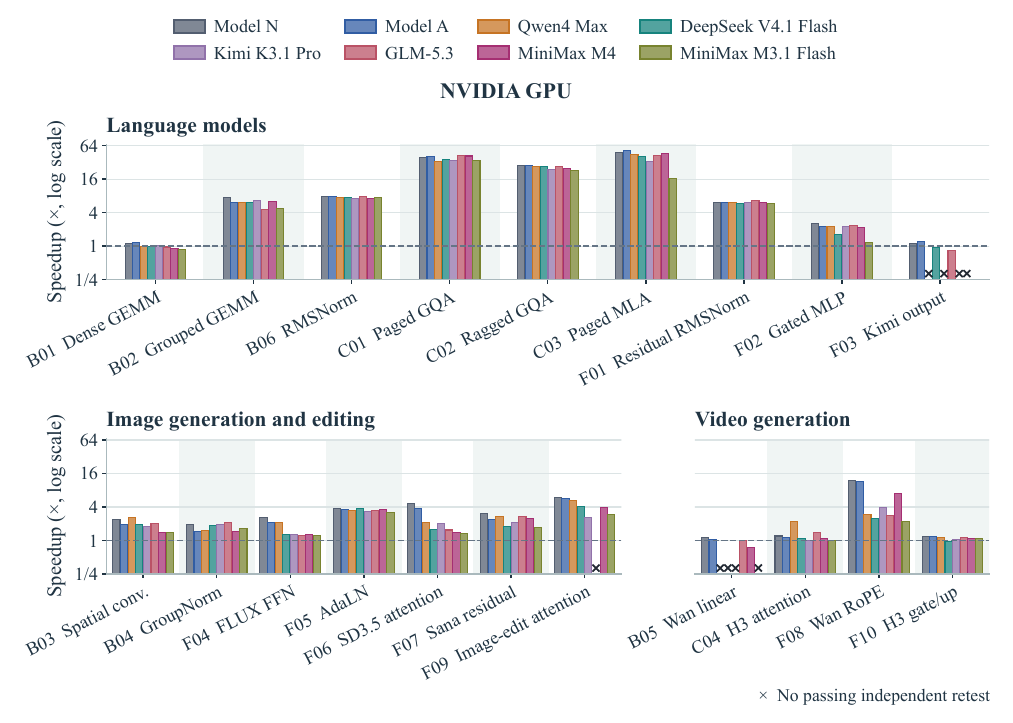}
\caption{\textbf{Independent retest speedups on the NVIDIA GPU, grouped by language, image, and video workloads.} The dashed line marks eager, and a cross marks a model--task pair without a passing retest.}
\label{fig:workloads-gpu}
\end{alignedfigure}

\end{minipage}

\begin{table}[H]
\centering\small
\caption{\textbf{Independent retest counts by workload.} Each task contributes eight model--task pairs. Pass counts pairs that pass all test cases. Faster counts those that also beat device-local PyTorch eager.}
\label{tab:workload-counts}
\renewcommand{\arraystretch}{1.18}
\begin{tabular*}{\linewidth}{@{\extracolsep{\fill}}lr*{3}{rr}@{}}
\toprule
& & \multicolumn{2}{c}{NVIDIA GPU} & \multicolumn{2}{c}{Zhenwu 810E} & \multicolumn{2}{c}{Ascend 950PR}\\
\cmidrule(lr){3-4}\cmidrule(lr){5-6}\cmidrule(lr){7-8}
Workload & Pairs & Pass & Faster & Pass & Faster & Pass & Faster\\
\midrule
Language models & 72 & 68 & 61 & 71 & 55 & 50 & 39\\
Image generation and editing & 56 & 55 & 55 & 50 & 42 & 34 & 11\\
Video generation & 32 & 28 & 25 & 32 & 9 & 16 & 4\\
\midrule
All workloads & 160 & 151 & 141 & 153 & 106 & 100 & 54\\
\bottomrule
\end{tabular*}
\end{table}

Table~\ref{tab:workload-counts} complements the mean savings in Table~\ref{tab:workload-savings} by separating correctness from speed. For example, all eight models beat eager on FLUX FFN (F04) on the NVIDIA GPU. On Zhenwu and Ascend, three models pass F04 on each device, and only one beats eager on each.
\clearpage
\begin{alignedfigure}
\centering
\includegraphics[width=.86\linewidth]{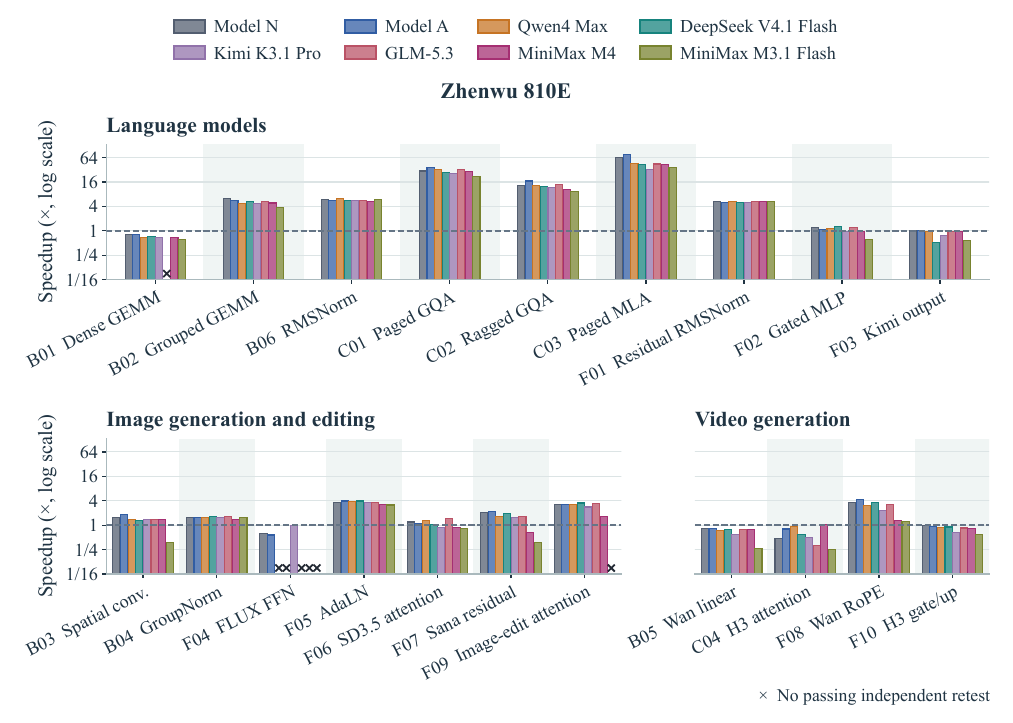}
\caption{\textbf{Independent retest speedups on Zhenwu 810E, grouped by language, image, and video workloads.} The dashed line marks eager, and a cross marks a model--task pair without a passing retest.}
\label{fig:workloads-ppu}
\end{alignedfigure}

\begin{alignedfigure}
\centering
\includegraphics[width=.86\linewidth]{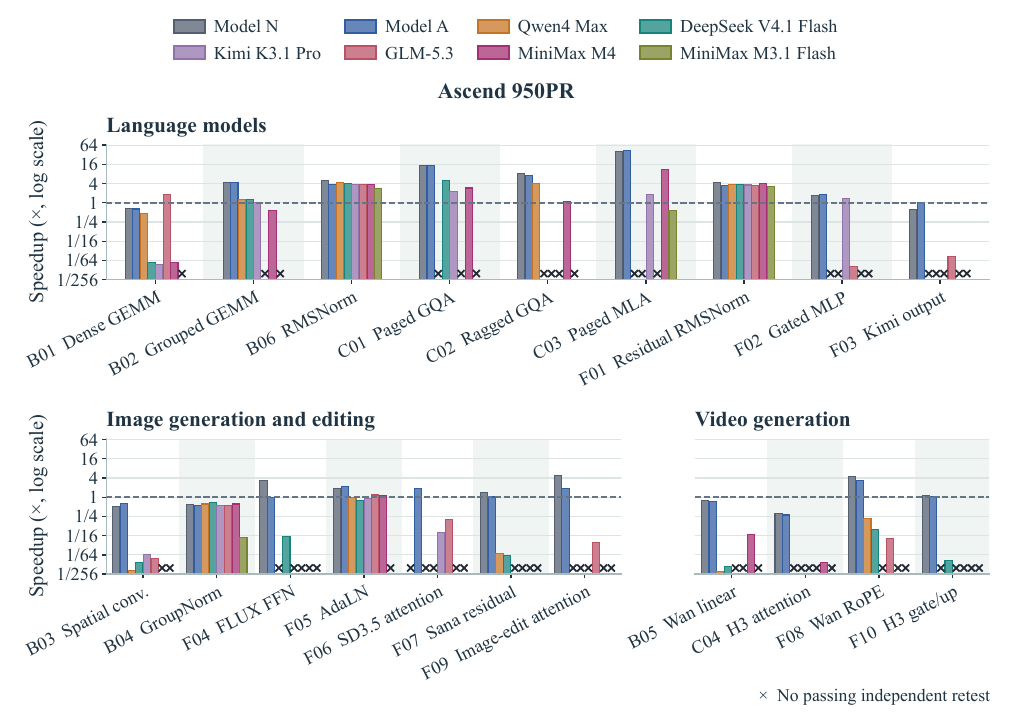}
\caption{\textbf{Independent retest speedups on Ascend 950PR, grouped by language, image, and video workloads.} The dashed line marks eager, and a cross marks a model--task pair without a passing retest.}
\label{fig:workloads-ascend}
\end{alignedfigure}

\noindent\begin{minipage}{\linewidth}
\subsection{Per-task optimization trajectories}
Within a panel, a step down marks a new fastest passing implementation. A horizontal segment can therefore contain many distinct revisions. The vertical scales are specific to each task.
\begin{alignedfigure}
\centering
\includegraphics[width=\linewidth]{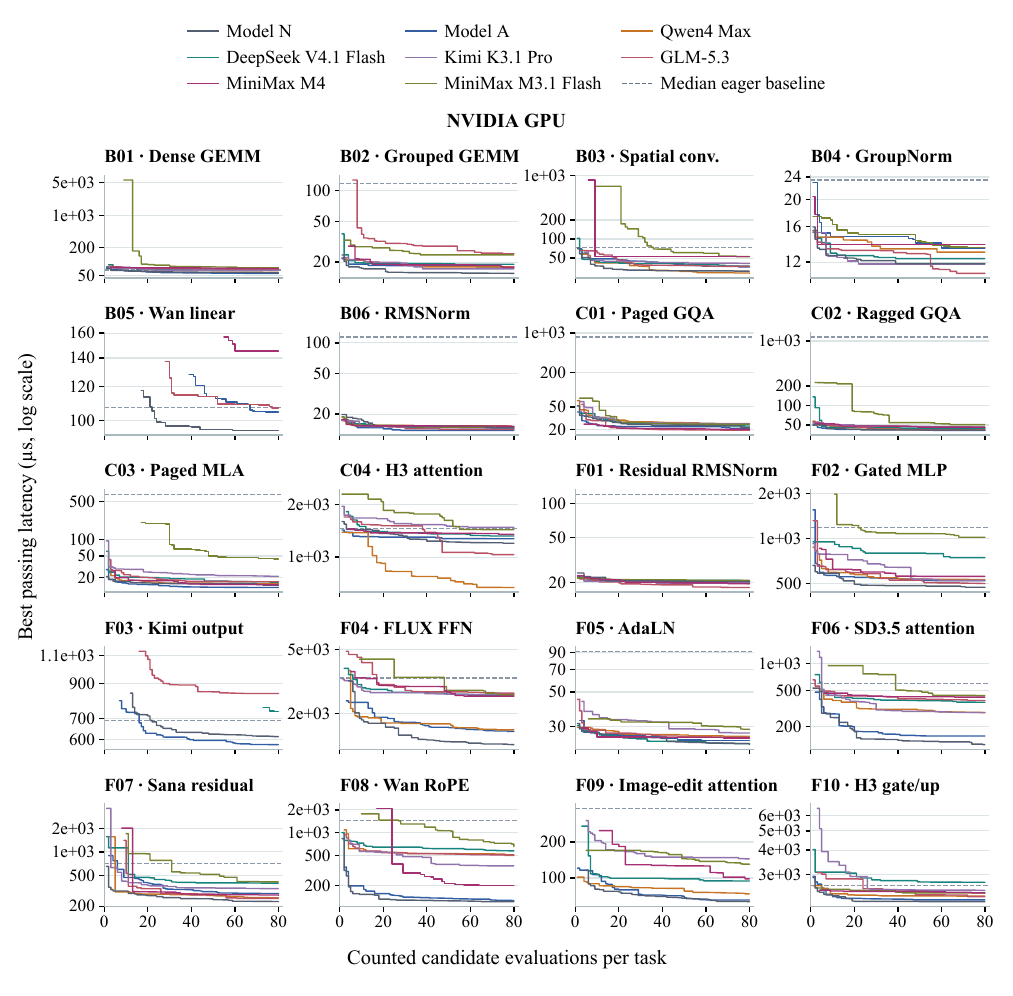}
\caption{\textbf{Per-task search trajectories on the NVIDIA GPU.} Step curves show the best passing measured latency on a logarithmic scale. The dashed horizontal reference in each panel is the median eager latency across the model runs for that task.}
\label{fig:trajectories-gpu}
\end{alignedfigure}

\end{minipage}

\begin{alignedfigure}
\centering
\includegraphics[width=\linewidth]{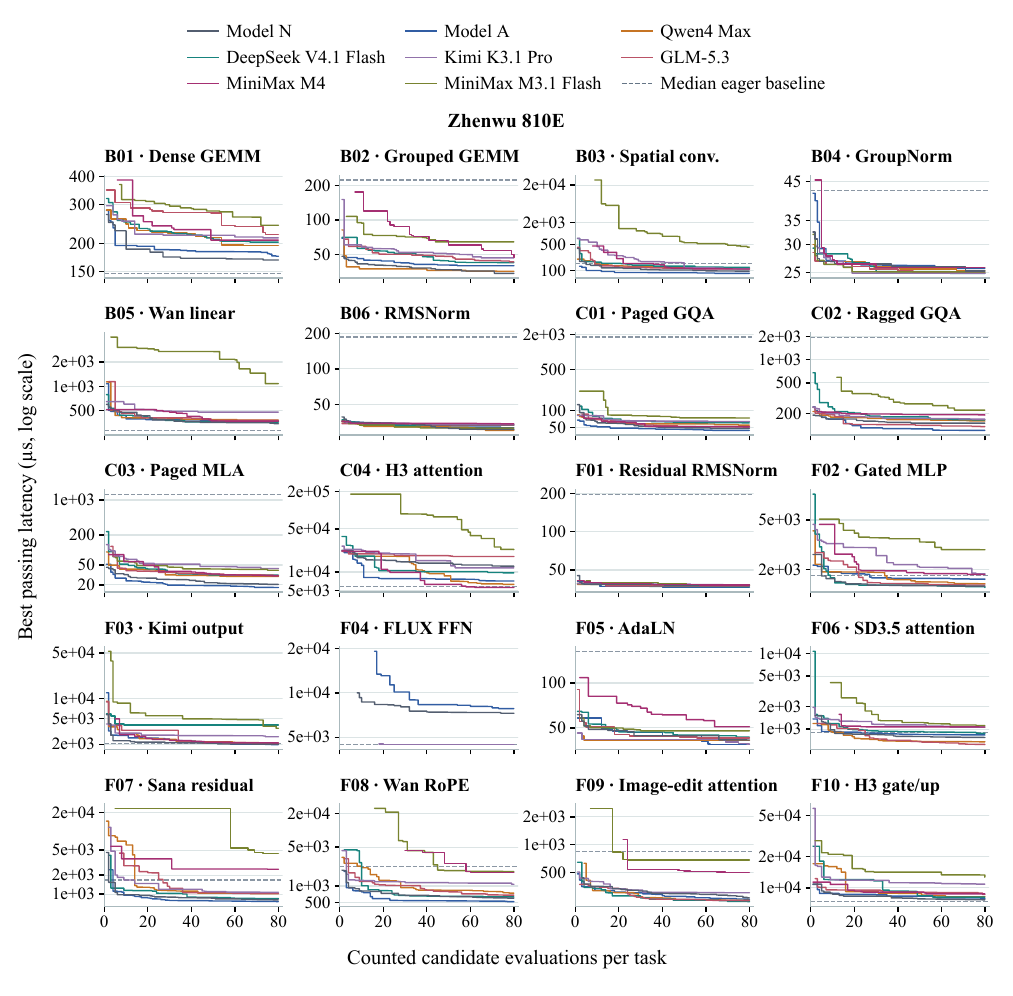}
\caption{\textbf{Per-task search trajectories on Zhenwu 810E.} Step curves show the best passing measured latency on a logarithmic scale. The dashed horizontal reference in each panel is the median eager latency across the model runs for that task.}
\label{fig:trajectories-ppu}
\end{alignedfigure}

\begin{alignedfigure}
\centering
\includegraphics[width=\linewidth]{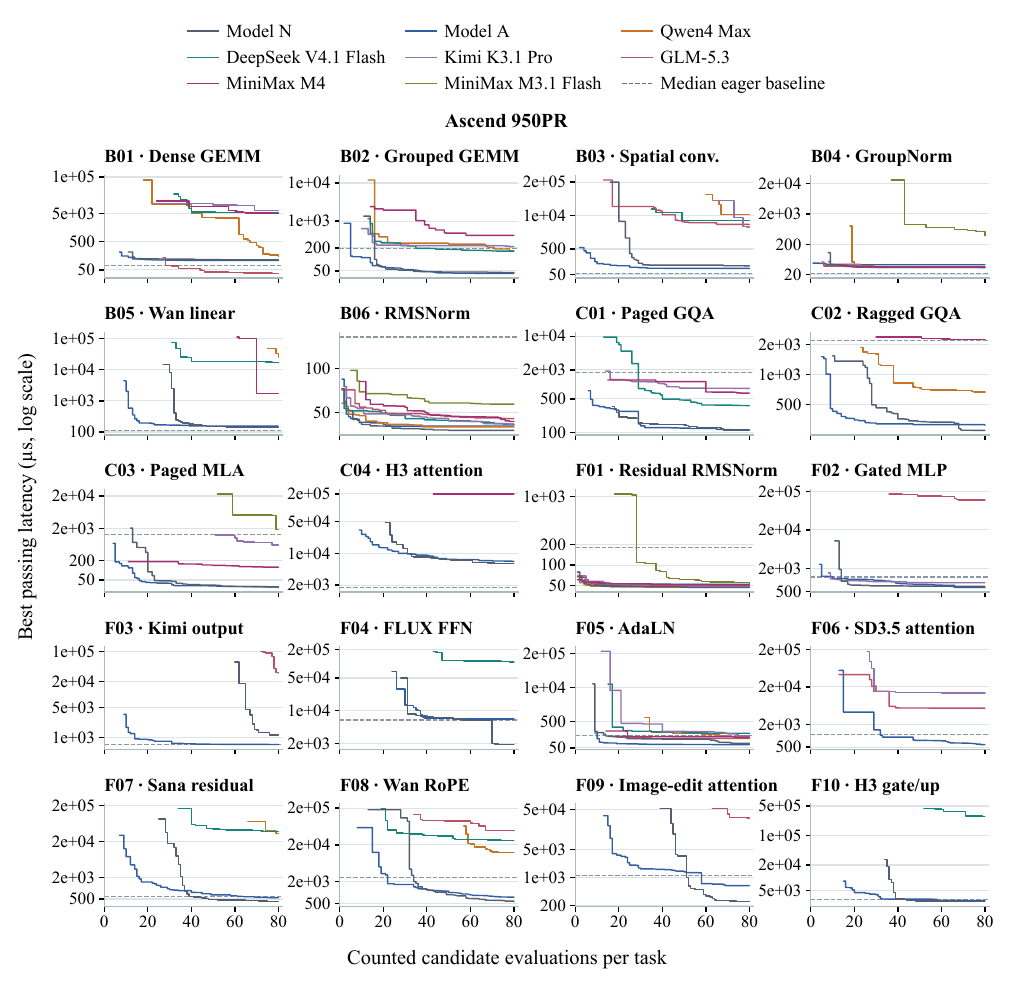}
\caption{\textbf{Per-task search trajectories on Ascend 950PR.} Step curves show the best passing measured latency on a logarithmic scale. The dashed horizontal reference in each panel is the median eager latency across the model runs for that task.}
\label{fig:trajectories-ascend}
\end{alignedfigure}

\end{document}